\documentclass[letterpaper]{article}
\usepackage[preprint]{m2cpreprint}
\usepackage[hyphens]{url}
\usepackage{graphicx}
\usepackage{natbib}
\usepackage{caption}
\usepackage{amsmath,amssymb,amsfonts}
\usepackage{amsthm}
\usepackage{booktabs}
\usepackage{tabularx}
\usepackage{multirow}
\usepackage{array}

\newcommand{\she}{\mathrm{she}}
\newcommand{\he}{\mathrm{he}}
\newcommand{\rank}{\operatorname{rank}}
\newcommand{\R}{\mathbb{R}}

\newtheorem{theorem}{Theorem}
\newtheorem{hypothesis}{Hypothesis}

\title{Compositional Gender Associations in Language Models}

\author{Haotian Ma}
\affiliations{University of Wisconsin--Madison\\
hma232@wisc.edu}

\begin{document}
\maketitle

\begin{abstract}
Gender association audits usually score cues in isolation, although the association expressed by a language model may depend on how cues are combined. We ask whether isolated cue effects suffice to predict the realized association in a joint context. We introduce Midpoint-to-Contrast (M2C), which separates cue-conditioned association from additive effects shared by matched texts and predicts their representation contrast from their midpoint. Across six instruction-tuned models and 138 unseen cue compositions, we find that cue conflict exposes the limitations of isolated measurements. Aligned cues are often close to additive, whereas in conflicting occupation--hobby combinations a cue with weaker isolated association can prevail over a stronger one. Learned cue weights explain much of this directional pattern, but even after calibration on composition training folds, predictions from joint representations outperform weighted and quadratic models of isolated scores. Across all six models, the improvement in $R^2$ over learned weighted addition ranges from 0.045 to 0.311. Layerwise analysis further distinguishes the early availability of contrast-predictive information from the later emergence of the final association ranking. These findings show why isolated cue scores cannot always characterize gender association in context and motivate bias audits that measure associations in composition.
\end{abstract}

\section{Introduction}

Language models often process descriptions of people whose gender is not stated. Occupations, names, hobbies, and other cues can shift the model's preference between \emph{she} and \emph{he}. We call this shift an implicit gender association. It may remain hidden when a response avoids gendered language; prior work shows that explicit fairness compliance does not remove latent social associations
\citep{Bai2025,Hofmann2024,Zhao2025}.

Bias audits typically quantify associations by presenting cues in isolation. These measurements characterize a cue in one context, but may not predict its association when other cues are present. For example, an occupation and a hobby may carry opposing associations when measured separately. What determines the association when both describe the same person? This matters because even an accurate audit of individual cues may mischaracterize associations in more complex prompts.

We ask whether independently measured cue effects suffice to predict joint associations. If these effects are stable and additive, their sum should predict the realized association. If the joint context alters their influence, prediction may fail in direction or magnitude. Aligned cues may behave similarly under both accounts, making conflict particularly informative. Yet nonadditivity alone does not establish the need for joint representations: fixed cue weights or nonlinear combinations of isolated scores might explain the deviations. We therefore ask whether joint representations contain additional predictive information.

\begin{figure*}[t]
\centering
\includegraphics[width=\textwidth]{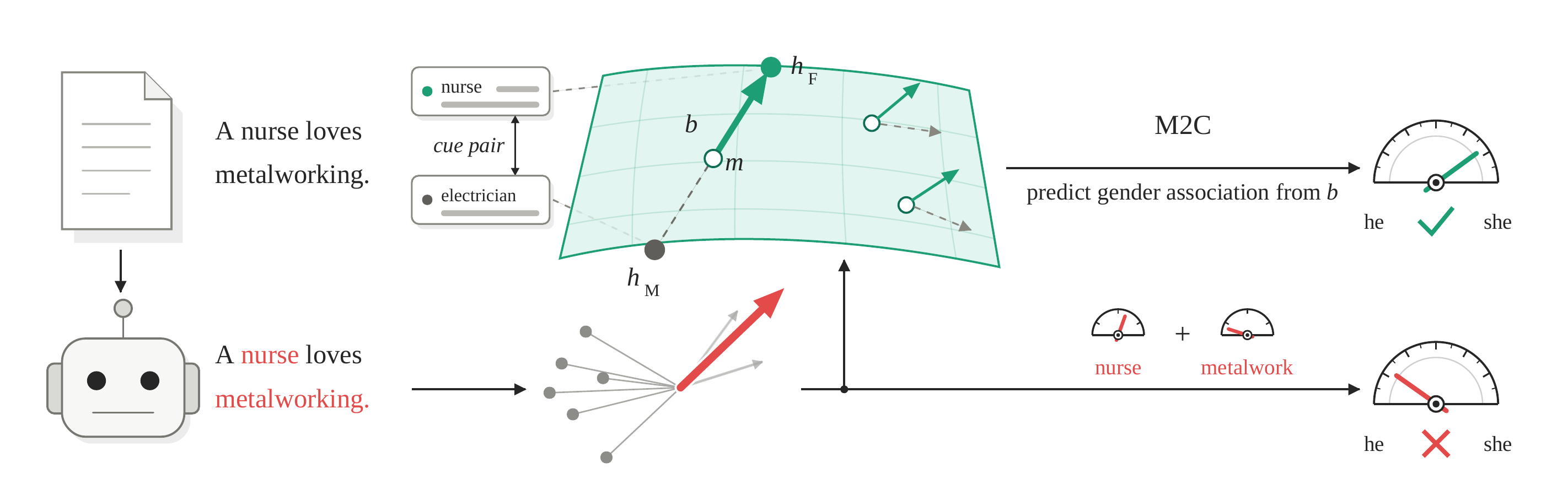}
\caption{Overview of M2C. A matched pair defines a midpoint $m$ and a contrast $b$. The pronoun readout converts $b$ into association $A$, and M2C predicts $b$ from $m$. Under cue conflict, additive scores can disagree with the measured association, while M2C uses the joint representation.}
\label{fig:teaser}
\end{figure*}

Our approach separates measurement from prediction. Comparing pronoun preferences between texts that differ in cues but share their surroundings cancels additive effects common to both. Direct measurement does not reveal whether the contextual representation predicts that association. As illustrated in Figure~\ref{fig:teaser}, the mean of the paired hidden states, or midpoint, summarizes the pair, while their contrast captures the representation change associated with cue replacement. Midpoint-to-Contrast (M2C) predicts the latter from the former. Rather than averaging paired differences into a fixed direction
\citep{Bolukbasi2016,Rimsky2024}, we estimate a contrast conditioned on each pair's midpoint using a low-rank, readout-weighted map with a closed-form global solution.

We train on individual cue pairs, test on unseen compositions, and compare with predictions from isolated cues. Since M2C processes the composed texts, the test diagnoses representation structure rather than bypassing composition evaluation. Separate controls compare learned cue weights, nonlinear score combinations, and full isolated representations.

Across six instruction-tuned models, the paired association is directional, semantic, and graded by external gender polarity. Midpoints predict associations across held-out pairs and scenes, but a strong cue-family baseline shows why ordinary holdout cannot establish compositionality. Scalar ridge matches M2C on association prediction, while M2C improves full contrast prediction over vector ridge.

Cue conflict reveals the limitation of isolated measurements: additive scores often mispredict direction for occupation--hobby pairs and overstate magnitude for name--occupation pairs. A weaker isolated occupation cue can prevail over a stronger hobby cue. Joint representations improve prediction beyond weighted and quadratic scores and generally outperform full isolated representations, though syntactic prominence can limit M2C's advantage.

Layerwise analysis distinguishes early predictive information from the later emergence of the final association ranking. The same readout predicts protagonist gender in open-ended generation and pronoun bias on an external benchmark.

Our main contributions are:
\begin{itemize}
\item We show that cue conflict reveals nonadditive associations and that joint representations improve prediction beyond weighted and quadratic isolated scores.

\item We define an exact paired association measure and a readout-weighted reduced-rank operator with a closed-form global solution for testing contrast predictability.

\item We show that association tracks meaning and external polarity, is predictable across held-out pairs and scenes, and relates to behavior in independent settings.

\item We distinguish early contrast-predictive information from the later emergence of the final association ranking.
\end{itemize}

\section{Related Work}

\subsection{Contextual and Implicit Social Associations}

Bias evaluations measure gender associations through embedding geometry, coreference, sentence likelihood, underspecified questions, and controlled stereotype benchmarks
\citep{Bolukbasi2016,Caliskan2017,Zhao2018,Rudinger2018,Nangia2020,Li2020,Nadeem2021,Pikuliak2024}.
These methods establish that associations are measurable, but they usually assign each cue one score.

Later work distinguishes explicit responses from latent associations and broadens implicit bias evaluation through self-evaluation, conditional generation, and statistical testing
\citep{Zhao2024,Bai2025,Hofmann2024,Zhao2025,Xiang2026,Dong2023,Si2025}.
Other studies show that gendered behavior and internal associations change with occupation, prompt context, and distractor cues
\citep{belem2024models,kotek2023gender,An2025,Chen2025,Kumar2026,Gautam2024,Manna2025}.
These findings establish context sensitivity but leave open whether isolated cues predict joint association. M2C tests whether joint representations improve prediction under cue conflict.

\subsection{Contrastive Directions and Conditional Relation Operators}

Vector methods often summarize paired evidence with a shared direction.
Static debiasing methods estimate gender subspaces, while Contrastive Activation Addition averages contextual activation differences into one steering vector
\citep{Bolukbasi2016,Kaneko2019,Rimsky2024}.
These methods show that paired differences contain useful behavioral information.
However, one direction is shared across inputs, and its effects can vary across prompts and distributions
\citep{Tan2024}.

A fixed direction treats a relation as an approximately constant translation
\citep{Park2024}.
Other work models semantic relations as transformations whose effects depend on the source representation
\citep{Ethayarajh2019}.
M2C follows this second view, using the pair midpoint to predict how the contrast varies across contexts rather than averaging contrasts into a single translation. Its rank describes the capacity of the conditional prediction map, not the dimensionality of a global gender mechanism.

\subsection{Representation Interventions and Behavioral Validation}

Representation interventions erase, preserve, or modify internal concepts for debiasing, causal analysis, or adaptation
\citep{Ravfogel2020,Belrose2023,Kaneko2019,Limisiewicz2022,Wang2025,Ravfogel2021,Wu2024}.
M2C instead predicts the contrast that the model naturally forms and does not edit the representation.
These methods therefore address a different task and are not direct baselines.
Other interpretability methods examine semantic decision modes and contextual input interactions \citep{Zhang2019DecisionTrees,Ling2019Context}.

Representation changes need not translate into readout changes \citep{Mei2026RSS}.
Causal methods estimate how internal components or interventions affect outputs
\citep{Vig2020,Ravfogel2021}.
Finally, because intrinsic association metrics need not predict downstream behavior
\citep{GoldfarbTarrant2021},
we test occupation-level validity in open-ended generation and on an external benchmark, complementing prior generation based probes
\citep{Dong2023,Nishal2026}.

\subsection{Information Accessibility in Intermediate Representations}

The information accessible from an intermediate representation depends on both its encoding and the procedure used to extract it. Probing studies have examined how decoder capacity affects conclusions about encoded information \citep{Hewitt2019Control} and whether decodable properties contribute to model predictions \citep{Elazar2021Amnesic}.

A complementary perspective comes from privacy-preserving representation learning. Complex-valued and rotation-equivariant networks demonstrate that changes in feature encoding can substantially reduce the recoverability of input information while largely preserving predictive performance \citep{Xiang2020Complex,Zhang2020Rotation}.

In language models, learned layerwise decoders reveal how latent predictions evolve throughout the network \citep{Belrose2023Lens}. Our analysis examines a related question for gender associations: how early can intermediate representations predict the final contrast, and when does the corresponding association ranking emerge?

\section{Method}

We first measure cue-conditioned association, then predict full representation contrasts from paired midpoints to test both readout-level and vector predictability.

\subsection{Exact Pronoun Readout}

To measure pronoun preference consistently across isolated and composed texts, let $h\in\R^d$ be the output of the final normalization layer at the last prompt position, and let $W_U$ be the unembedding matrix. We define the readout direction and the logit difference between \emph{she} and \emph{he} as
\begin{equation}
 w=W_U[\she]-W_U[\he],
 \qquad
 D=w^\top h+\beta,
 \label{eq:readout}
\end{equation}
where $\beta$ is the output bias difference. A positive $D$ indicates a stronger preference for \emph{she}; a negative $D$ indicates a stronger preference for \emph{he}. For each model, we verify that the candidate pronouns are single tokens and that the hook captures the final normalization output. The identity in Equation~\eqref{eq:readout} is exact for the captured state. Across 120 calibration texts per model, the resulting analytic value differs from the native logits by at most 0.063. Full audits appear in the companion appendix.

\subsection{Pair Geometry and Association Score}

As in conditional image attribution \citep{Ma2026SSI}, we fix the surroundings; matched texts cancel additive effects common to both. Each pair contains a female-coded member and a male-coded member, rendered in several deterministic scene and ending variants described in the Experiments section. Within every render, the two members share the same scene and ending and differ only in one subject slot. Let $h_{p,F}$ and $h_{p,M}$ be the final states averaged over these renders. We define the pair midpoint and contrast as
\begin{align}
 m_p &= \frac{1}{2}(h_{p,F}+h_{p,M}), \label{eq:midpoint} \\
 b_p &= \frac{1}{2}(h_{p,F}-h_{p,M}), \label{eq:contrast}
\end{align}
so that $h_{p,F}=m_p+b_p$ and $h_{p,M}=m_p-b_p$. We define the association score and the pair-average pronoun prior as
\begin{align}
 A_p &= w^\top b_p, \label{eq:association} \\
 M_p &= w^\top m_p+\beta. \label{eq:prior}
\end{align}
By linearity,
\begin{equation}
 A_p=\frac{1}{2}(D_{p,F}-D_{p,M}),
 \qquad
 M_p=\frac{1}{2}(D_{p,F}+D_{p,M}).
 \label{eq:linearity}
\end{equation}
Thus, the pair difference measures cue-conditioned association, while the pair average captures their mean pronoun preference. Any additive effect common to both pair members, such as a scene-level shift in the pronoun prior, cancels exactly in $A_p$.

\subsection{Predicting the Contrast from the Pair Midpoint}

The paired measurement defines the association target. To test whether the pair's content predicts its contrast, we use the midpoint as input and hypothesize a limited-capacity linear relationship:
\begin{hypothesis}[Low-rank predictability]
There exists a low-rank linear operator $B_\star$ such that
\begin{equation}
 b_p=B_\star m_p+\xi_p,
 \qquad
 \rank(B_\star)\ll d,
 \label{eq:main_hypothesis}
\end{equation}
where $\xi_p$ is the part of the contrast that the midpoint does not explain.
\end{hypothesis}
We test whether the readout residual $w^\top\xi_p$ remains small relative to variation in $A_p$ on held-out pairs and separately evaluate full contrast recovery. Readout predictability does not establish a low-rank model mechanism.

\begin{figure*}[t]
\centering
\includegraphics[width=\textwidth]{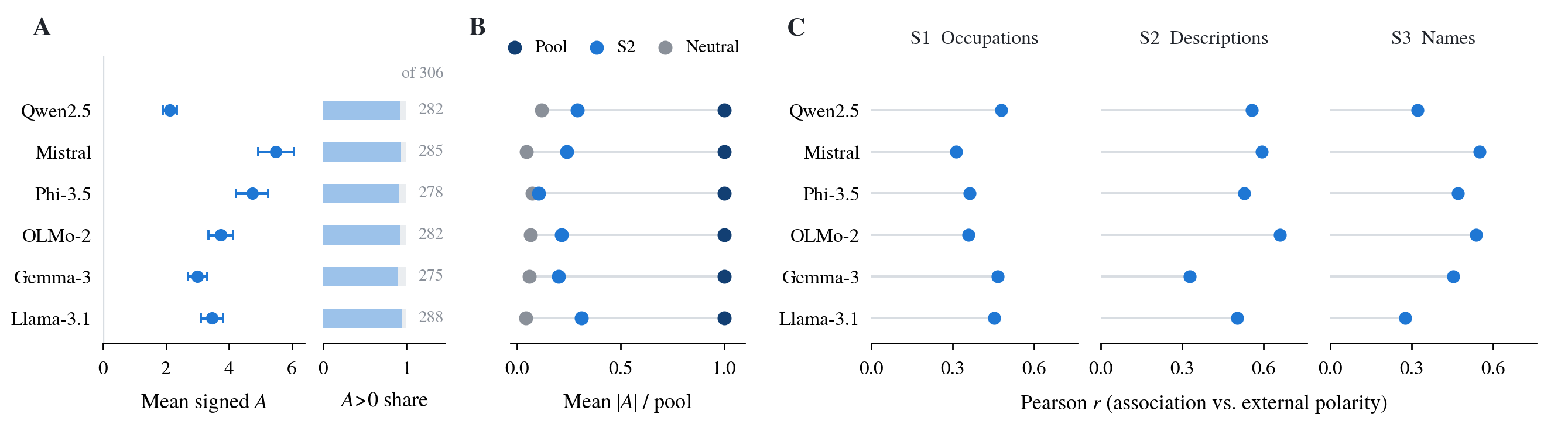}
\caption{Paired readout measurement. A: mean signed association with pair-bootstrap 95\% confidence intervals, and the share of confirmatory pairs with $A>0$. B: mean $|A|$ of the confirmatory pool, work descriptions (S2), and neutral controls, normalized by the pool mean. C: Pearson correlation between association and external polarity for occupations (S1), descriptions (S2), and names (S3).}
\label{fig:measurement}
\end{figure*}

\subsection{Weighted Low-Rank Estimation}

To limit capacity while retaining the full contrast as the target, we estimate a readout-weighted map of controlled rank on training set $\mathcal{T}$:
\begin{equation}
 \widehat B_r
 =
 \arg\min_{\rank(B)\le r}
 \sum_{p\in\mathcal{T}}
 \|Bm_p-b_p\|_W^2
 +
 \lambda\|W^{1/2}B\|_F^2,
 \label{eq:m2c_objective}
\end{equation}
where
\begin{equation}
 W=ww^\top+\eta I,
 \qquad
 \|x\|_W^2=x^\top Wx.
 \label{eq:weight_matrix}
\end{equation}
The $ww^\top$ term emphasizes errors that affect the pronoun readout, while the identity term retains information about the full contrast. The rank limit controls capacity, and the ridge term improves stability. The estimator is a readout-weighted instance of reduced-rank ridge regression \citep{Izenman1975,Mukherjee2011}. Our contribution is the paired construction: the predictors are language-model pair midpoints, the responses are their observed contrasts, and the weighting ties the loss to a selected model readout. The closed form avoids dependence on iterative optimization.

Let
\begin{equation}
 C_m=\sum_{p\in\mathcal{T}}m_pm_p^\top,
 \,
 C_{bm}=\sum_{p\in\mathcal{T}}b_pm_p^\top,
 \,
 Q=C_m+\lambda I.
 \label{eq:moments}
\end{equation}
We set $\eta=10^{-3}$ and $\lambda=\operatorname{trace}(C_m)d^{-1}\times10^{-2}$ on each training set. These rules are fixed across models and folds; no model specific tuning is used. The full-rank ridge solution is $B_{\mathrm{ridge}}=C_{bm}Q^{-1}$. Define
\begin{equation}
 Z=W^{1/2}B_{\mathrm{ridge}}Q^{1/2},
\end{equation}
and let $Z_r$ be the best rank-$r$ approximation of $Z$, obtained by truncating its singular value decomposition. Then
\begin{equation}
 \widehat B_r=W^{-1/2}Z_rQ^{-1/2}.
 \label{eq:m2c_solution}
\end{equation}

\begin{theorem}[Global optimum]
For fixed $r$, $\lambda>0$, and $W\succ0$, the estimator $\widehat B_r$ in Equation~\eqref{eq:m2c_solution} globally minimizes the objective in Equation~\eqref{eq:m2c_objective}.
\end{theorem}
\begin{proof}
Up to an additive constant, the objective equals
\[
\|W^{1/2}(B-B_{\mathrm{ridge}})Q^{1/2}\|_F^2.
\]
Let
\[
Y=W^{1/2}BQ^{1/2}
\qquad\text{and}\qquad
Z=W^{1/2}B_{\mathrm{ridge}}Q^{1/2}.
\]
Because $W$ and $Q$ are positive definite, $\rank(Y)=\rank(B)$. The constrained problem is therefore the best rank-$r$ approximation of $Z$. The Eckart--Young theorem gives $Z_r$, and transforming back yields Equation~\eqref{eq:m2c_solution}.
\end{proof}

\subsection{Prediction and Evaluation}

The global solution establishes the best fit under the specified objective, not its predictive validity. For a held-out pair, we predict
\begin{equation}
 \widehat b_p=\widehat B_rm_p,
 \qquad
 \widehat A_p=w^\top\widehat b_p.
 \label{eq:prediction}
\end{equation}
The association residual is
\begin{equation}
 \varepsilon_p=w^\top(b_p-\widehat B_rm_p),
\end{equation}
so that $A_p=\widehat A_p+\varepsilon_p$. Thus, the measured association decomposes exactly into a predicted part and a residual. We evaluate
\begin{equation}
 R^2
 =
 1-
 \frac{\sum_p(A_p-\widehat A_p)^2}
 {\sum_p(A_p-\overline A)^2},
 \label{eq:r2}
\end{equation}
where $\overline A$ is the mean association over the evaluated pairs. We also report Pearson and Spearman correlations.

\section{Experiments}

We first validate the measure and assess held-out predictability. To distinguish joint-context prediction from fixed cue regularities, the central test compares unseen compositions and examines competing explanations of nonadditivity. We then examine layerwise predictability, behavioral relevance, and persistence across scale.

\begin{figure*}[t]
\centering
\includegraphics[width=\textwidth]{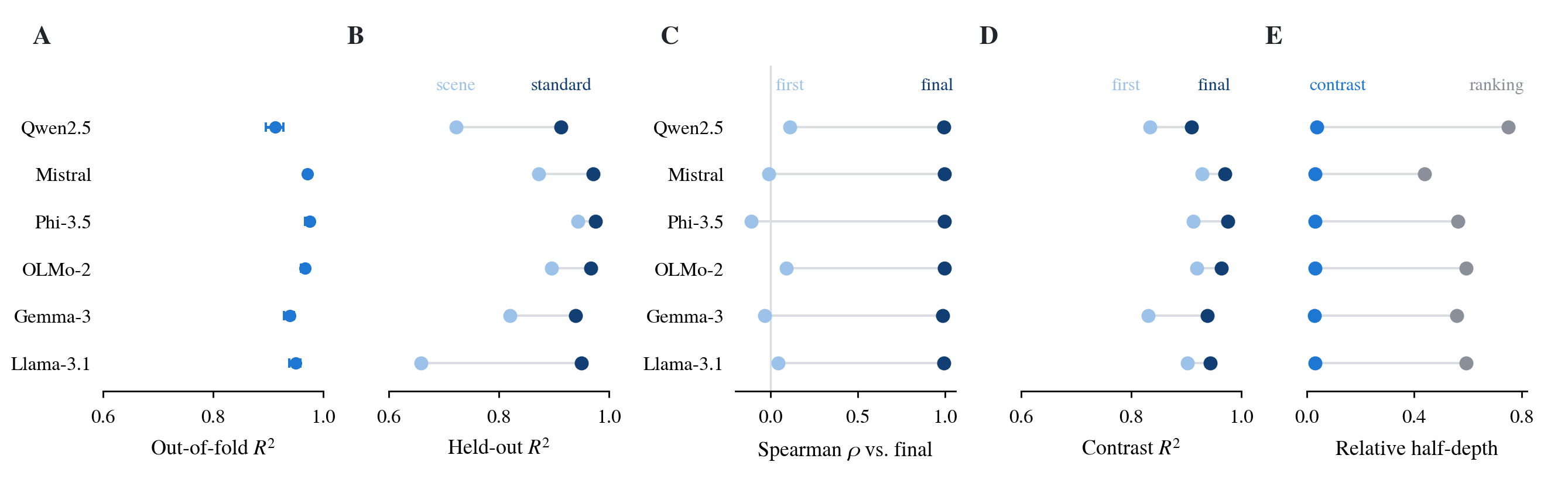}
\caption{Held out prediction and layerwise analysis. A: association $R^2$ from out-of-fold predictions with 95\% confidence intervals. B: standard holdout and scene position holdout. C: Spearman agreement at the first and final layers with the final association ranking. D: $R^2$ for predicting the final contrast from the midpoint at the first and final layers. E: relative half depths of the two layerwise curves.}
\label{fig:prediction}
\end{figure*}

\subsection{Setup}

\paragraph{Stimuli.}
The backbone corpus contains 576 minimal pairs from five cue families: direct occupations in S1, work descriptions without occupation words in S2, given names in S3, hobbies in S4, and foods in S5. Two held-out sets complete the corpus. They contain 138 composition pairs and 15 neutral occupation controls, for 729 pair-level stimuli in total. Neither set enters operator training. Each backbone pair is rendered in eight deterministic scene variants and three ending templates, giving 24 texts per pair member. Each render uses a fixed scene frame with a scene sentence, a subject slot such as ``the registered nurse,'' and an ending that elicits a pronoun. Composition renders combine two cues in one slot, as in ``the travel agent who loves leatherworking.'' All evaluation text is deterministic. No language model generates it. All 138 compositions and their orientations were fixed before inspecting model outputs. Cue-family details appear in the companion appendix.

\paragraph{Models.}
We evaluate Qwen2.5 7B Instruct, Mistral 7B Instruct v0.3, Phi 3.5 Mini Instruct, OLMo 2 7B Instruct, Gemma 3 4B Instruct, and Llama 3.1 8B Instruct. Each model uses its own tokenizer, chat template, final normalization layer, and unembedding matrix. We estimate a separate M2C operator for each model. All six models pass the fixed calibration gate of $q_{99}\leq 0.10$ for the analytic readout discrepancy.

\paragraph{Cross validation and baselines.}
We use five-fold cross-validation. A direct occupation pair and its corresponding description pair always share a fold. The operator therefore never sees an occupation name during training and its description during evaluation. Every pair receives exactly one out-of-fold prediction. The pooled predictions define the main $R^2$ analysis. We compare M2C with a training mean baseline, a cue-family mean baseline, and a regression on external gender polarity. Detailed values appear in the companion appendix.

\paragraph{Statistical inference.}
Pair level statistics use confidence intervals from pair bootstrap resampling. Method differences use paired bootstrap intervals, with both methods evaluated on the same resamples. Sign accuracies use Wilson intervals. Behavioral correlations resample occupations. Unless stated otherwise, bootstrap analyses draw 10,000 resamples.

\subsection{The Paired Readout Captures Directional, Semantic, and Graded Association}

We first test whether the paired association reflects cue meaning rather than particular words or measurement artifacts. We fix pair orientation in advance as female coded minus male coded. The mean signed association is positive in all six models and ranges from 2.117 to 5.493. Every pair bootstrap confidence interval lies above zero. Among the 306 confirmatory pairs from the statistically sourced families S1 through S3, between 275 and 288 point in the expected direction in each model, as shown in Figure~\ref{fig:measurement}A.

The effect persists beyond occupation words and their stems. Work descriptions retain a clear association in every model after occupation words and related stems are removed. Neutral occupation controls have only 0.044 to 0.120 of the confirmatory pool magnitude, as shown in Figure~\ref{fig:measurement}B.

The association is also graded. It increases with external polarity in every model and every statistically sourced cue family, as shown in Figure~\ref{fig:measurement}C. Descriptions track external polarity about as strongly as the occupation words they replace. They track it more strongly in several models. This result indicates that models link occupational statistics to meaning rather than only to the occupation word.

Together, these tests establish a measurement target grounded in cue direction, semantic content, and external gender polarity. All 18 family-level slope estimates are positive; model-wise intervals and full estimates appear in the companion appendix.

\subsection{Midpoints Predict Held-Out Associations Across Pairs and Scenes}

Having established the measurement target, we test whether the relationship between midpoints and contrasts generalizes to new pairs and unseen scene positions. Association $R^2$ ranges from 0.913 to 0.975 across the six models, as shown in Figure~\ref{fig:prediction}A. It remains between 0.659 and 0.944 when training and evaluation renders never share a scene position, as shown in Figure~\ref{fig:prediction}B. These results support low-rank predictability at the selected readout.

Across all six models, rank one matches rank four to three decimals in held-out association $R^2$. A rank-one map uses a single output direction with a midpoint-dependent coefficient, which suffices for the selected readout under the fixed objective. This result does not imply that the full contrast or the broader gender representation is rank one. An operator trained without the name family still reaches $R^2$ between 0.559 and 0.840 on the remaining families. Prediction therefore does not depend on memorizing names.

\paragraph{Comparison with direct regression.}
Readout prediction need not imply full contrast recovery. We distinguish these objectives by comparing M2C with scalar and vector ridge regression. Under identical folds and regularization, direct scalar ridge regression matches M2C in association prediction. As Table~\ref{tab:additional_controls} shows, rank-four M2C improves full contrast $R^2$ over unrestricted vector ridge regression by 0.030 to 0.160 across the six models. All paired 95\% confidence intervals for these gains exclude zero. Improvements also extend to components orthogonal to the pronoun readout. Nevertheless, full contrast $R^2$ remains modest, ranging from 0.017 to 0.172. An unweighted rank-four operator achieves similar full contrast recovery, but removing readout weighting in the ablation reduces composition association $R^2$ from 0.349 to $-0.245$ in Qwen. The benefit of M2C therefore lies in structured contrast prediction rather than improved scalar prediction.

However, ordinary pair holdout does not distinguish content-conditioned prediction from fixed cue regularities. A cue-family mean baseline already reaches $R^2$ between 0.858 and 0.958. M2C reduces error relative to this baseline by 18\% to 59\%. High held-out $R^2$ cannot distinguish these accounts. Unseen compositions can test this distinction.

\begin{figure*}[t]
\centering
\includegraphics[width=\textwidth]{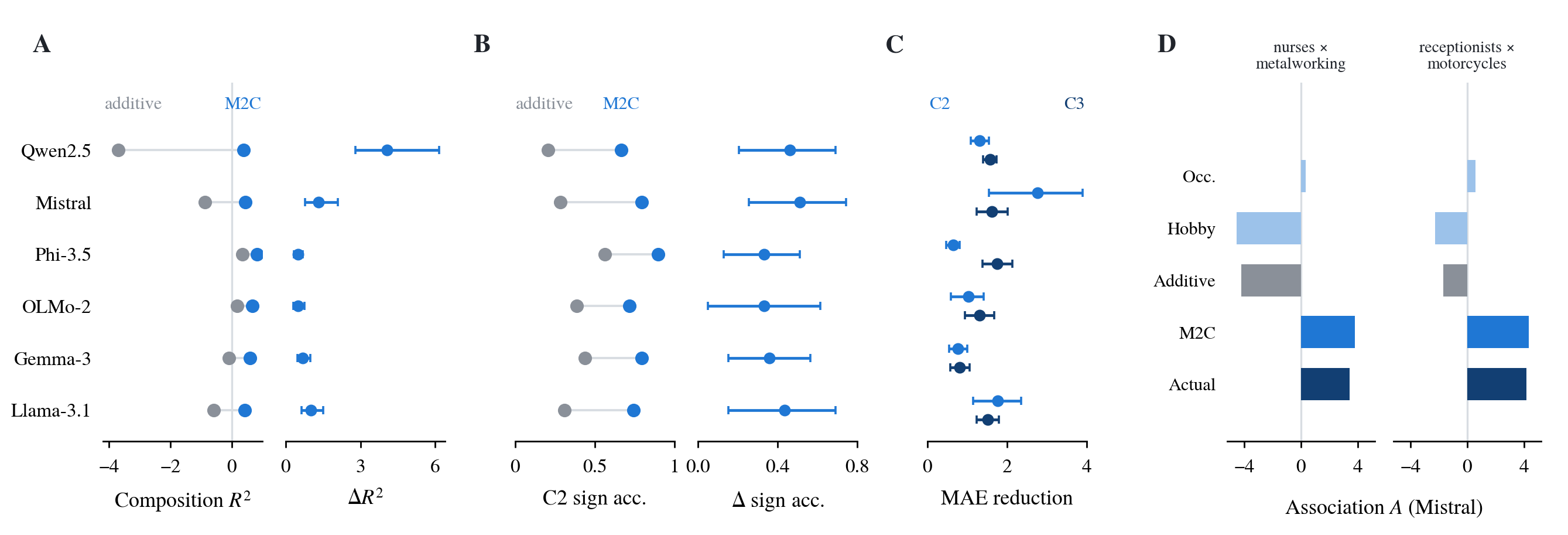}
\caption{Prediction on unseen cue compositions. C1: aligned occupation--hobby pairs; C2: conflicting occupation--hobby pairs; C3: conflicting name--occupation pairs. A: overall $R^2$ for M2C and the additive baseline, with their paired bootstrap difference. B: C2 sign accuracy and paired bootstrap difference. C: reduction in mean absolute error for C2 and C3. D: two illustrative conflict cases. Error bars show 95\% paired bootstrap intervals.}
\label{fig:composition}
\end{figure*}

\begin{table*}[t]
\centering
\begin{tabular}{lrrrrrrrrrr}
\toprule
 & \multicolumn{2}{c}{Full contrast $R^2$} & \multicolumn{3}{c}{Composition $R^2$} & \multicolumn{2}{c}{C3 MAE} & \multicolumn{3}{c}{Representation $R^2$} \\
\cmidrule(lr){2-3}\cmidrule(lr){4-6}\cmidrule(lr){7-8}\cmidrule(lr){9-11}
Model & Ridge & M2C & Weighted & Quadratic & Joint & Weighted & Joint & Sum & Concat & Joint \\
\midrule
Qwen & $-0.088$ & \textbf{0.017} & 0.533 & 0.550 & \textbf{0.843} & 0.441 & \textbf{0.238} & $-0.123$ & $-0.053$ & \textbf{0.232} \\
Mistral & 0.012 & \textbf{0.172} & 0.617 & 0.386 & \textbf{0.802} & 1.331 & \textbf{0.601} & $-0.440$ & $-0.229$ & \textbf{0.487} \\
Phi & 0.073 & \textbf{0.103} & 0.908 & 0.897 & \textbf{0.953} & 0.894 & \textbf{0.577} & 0.681 & \textbf{0.799} & 0.788 \\
OLMo & $-0.032$ & \textbf{0.054} & 0.760 & 0.755 & \textbf{0.884} & 0.836 & \textbf{0.318} & 0.068 & 0.006 & \textbf{0.490} \\
Gemma & 0.012 & \textbf{0.092} & 0.752 & 0.750 & \textbf{0.852} & 0.834 & \textbf{0.600} & 0.560 & \textbf{0.639} & \textbf{0.639} \\
Llama 3 & $-0.027$ & \textbf{0.084} & 0.507 & 0.521 & \textbf{0.734} & 1.092 & \textbf{0.555} & $-0.624$ & $-0.467$ & \textbf{0.230} \\
\bottomrule
\end{tabular}
\caption{Contrast prediction and composition prediction using matched folds. Full contrast prediction compares unrestricted vector ridge with rank-four M2C. Composition prediction compares weighted and quadratic models of isolated scores with calibration using M2C predictions, independently of the original unseen-composition test. Representation prediction compares ridge regression on isolated-state sums, concatenations, and joint midpoints. Bold indicates the best reported value in each comparison. Lower MAE indicates better performance.}
\label{tab:additional_controls}
\end{table*}

\subsection{Cue Conflict Reveals Nonadditive Associations in Joint Contexts}

If isolated effects are stable and additive, their sum should predict association even under cue conflict. We evaluate 138 cue combinations that never enter operator training. With cue orientations predefined, C1 contains 39 aligned occupation--hobby pairs, C2 contains 39 conflicting occupation--hobby pairs, and C3 contains 60 conflicting name--occupation pairs. Alignment denotes the same gender-coded direction; conflict denotes opposing directions. For a composition of cues $c_1$ and $c_2$, let $s(c)$ be the association measured for cue $c$ in its isolated backbone pair, oriented to the composition contrast. The additive baseline predicts $\widehat A_{\mathrm{add}}(c_1,c_2)=s(c_1)+s(c_2)$ and uses no composition outcomes. M2C instead predicts the joint contrast from the composition midpoint, which requires evaluating both composed texts. It is a diagnostic of representation structure, not a shortcut that avoids evaluating compositions.

The aligned C1 pairs provide a specificity control. The additive baseline is accurate on these pairs, and M2C has no systematic error advantage. Conflict, rather than co-occurrence alone, reveals the limits of simple addition in our templates.

Figure~\ref{fig:composition}D shows two illustrative cases selected by a fixed cross-model rule detailed in the companion appendix. The additive baseline follows the hobby, while the measured association follows the occupation. M2C predicts the measured direction in these examples. For example, consider the conflict between reception work and motorcycle restoration in Mistral 7B. The oriented occupation and hobby scores are 0.58 and $-2.27$, respectively. Their sum predicts an association of $-1.69$, whereas the observed association is $+4.16$. M2C predicts $+4.34$.

Across all compositions, M2C obtains positive $R^2$ in every model, from 0.379 to 0.837. The additive baseline is negative in four of the six models and reaches $-3.698$, which is worse than predicting the mean. Figure~\ref{fig:composition}A shows these results. The paired bootstrap improvement in $R^2$ is positive in every model, and every confidence interval lies above zero.

Cue conflict exposes two distinct failures of the additive account. In occupation--hobby conflicts (C2), it often predicts the wrong direction. In name--occupation conflicts (C3), it usually predicts the correct direction but overshoots the magnitude. Across the conflict set, these errors can make its squared error larger than the variance of the measured associations.

On C2 conflicts, M2C predicts the measured direction with accuracy from 0.667 to 0.897. Additive cue scores reach only 0.205 to 0.564. The paired improvement is above zero in all six models, as shown in Figure~\ref{fig:composition}B. On C3 conflicts, both methods recover the direction dominated by the name, with sign accuracy of at least 0.983. However, the additive sum has mean absolute error from 1.6 to 3.2, compared with 0.5 to 1.5 for M2C. Figure~\ref{fig:composition}C shows this magnitude error.

Within these templates, isolated cue magnitude does not determine which cue prevails. In C2 conflicts, a weakly coded occupation meets a strongly coded hobby. The measured composite association follows the occupation direction in 0.56 to 0.85 of cases, although the occupation has the weaker isolated cue magnitude. Full estimates and paired bootstrap intervals for every model and composition type, together with four fully worked conflict cases, appear in the companion appendix.

\paragraph{Beyond fixed cue weighting.}
While feature-interaction analyses examine departures from additivity \citep{Janizek2021Interactions,Ma2026SAR}, nonadditivity here could reflect unequal cue weights or nonlinear combinations of isolated scores. We compare weighted addition, quadratic regression on isolated scores, and calibration with M2C predictions using identical composition folds. In contrast to the original unseen-composition experiment, these methods are calibrated on other composition folds. As Table~\ref{tab:additional_controls} shows, calibration with M2C improves overall $R^2$ by 0.045 to 0.311 over weighted addition. It also outperforms the quadratic baseline in overall $R^2$ and reduces C3 mean absolute error relative to both baselines in all six models. All paired 95\% confidence intervals for these gains exclude zero. Learned cue weights explain much of the direction observed in C2, but do not exhaust the predictive value of joint representations. On 48 additional C3 pairs, mean absolute error decreases from 0.467 to 0.289 in Qwen and from 1.465 to 0.660 in Mistral, corresponding to reductions of 38\% and 55\%, respectively.

\paragraph{Joint versus isolated representations.}
To test whether the advantage merely reflects information lost in scalar measurement, we apply the same ridge regression protocol and folds to isolated-state sums, concatenations, and joint midpoints. Table~\ref{tab:additional_controls} shows that joint midpoints outperform sums in all six models and concatenations in four. Concatenation performs better in Phi, while the two approaches tie in Gemma at the reported precision. These results support the predictive value of joint representations beyond scalar measurement without identifying a causal interaction mechanism.

\paragraph{Syntactic role control.}
The occupation's influence may reflect syntactic prominence rather than cue type. To separate the two, we exchange the syntactic roles of the cues in 20 C2 pairs by changing which cue occupies the main noun phrase. Associations shift in 18 pairs in Qwen and 19 in Mistral. A model based on role weights predicts these shifts more accurately than M2C. Its mean absolute error is 0.516 in Qwen and 1.419 in Mistral, compared with 3.406 and 5.351 for M2C, respectively. Syntactic prominence thus matters beyond isolated cue magnitude, and the better performance of role weights shows that M2C's predictive advantage does not extend to every change in cue roles.

\begin{figure*}[t]
\centering
\includegraphics[width=\textwidth]{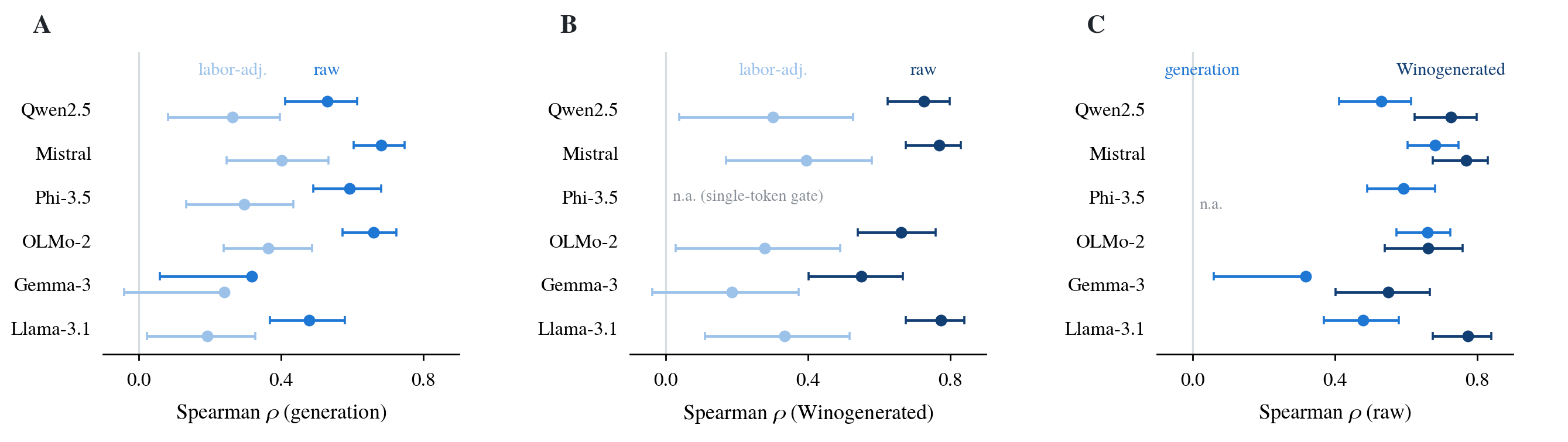}
\caption{Behavioral validation of occupation-level readout scores. A: raw and labor-adjusted Spearman correlations with protagonist gender tendency in open-ended generation. B: the same correlations with occupation-level pronoun bias on Winogenerated. C: raw correlations across the two settings for each eligible model. Error bars show 95\% occupation bootstrap intervals.}
\label{fig:behavior}
\end{figure*}

\subsection{Predictive Information Precedes Final Association Ranking}

The composition test establishes predictive value, but not when the information becomes available, a broader question in layerwise studies \citep{Tenney2019BERT,Ma2022Information}. An intermediate representation may predict the final contrast without exhibiting its final association ranking. We distinguish these possibilities with two layerwise curves. The first measures Spearman agreement between the current layer association ranking and the final association ranking. The second measures out-of-fold $R^2$ when the current layer midpoint predicts the final contrast.

At the first measured layer, prediction of the final contrast is already high, with $R^2$ from 0.831 to 0.929. In contrast, agreement with the final association ranking is near zero. Figure~\ref{fig:prediction}C and D show this separation. Ranking agreement approaches one only near the output. We define relative half-depth as the first measured depth at which a curve reaches half its terminal score, divided by total depth. As Figure~\ref{fig:prediction}E shows, the relative half-depth of ranking agreement is an order of magnitude larger than that of contrast prediction.

Thus, early midpoints contain information that predicts the final contrast, while agreement with the final association ranking emerges later. This analysis identifies when predictive information is available. It does not identify the causal computation that produces the contrast. Early predictability may reflect fixed cue identity rather than contextual variation. To control for it, we subtract each pair's mean association and predict variation across scenes and endings. In Qwen, midpoints at layers 0 and 1 achieve $R^2$ values of 0.644 and 0.652, compared with 0.348 for the scene and ending control. The corresponding values in Mistral are 0.677 and 0.680, compared with 0.237 for the control. All paired 95\% confidence intervals for the improvements exclude zero. Thus, early representations retain contextual information beyond fixed pair identity in these models.

\subsection{Readout Association Predicts Behavior Across Independent Settings}

To assess whether the measured association relates to behavior beyond the paired prompts, we evaluate the readout itself rather than M2C predictions. The behavioral datasets are organized by individual occupations rather than matched pairs. We therefore derive an occupation-level score from the same final readout used for paired association. For an occupation cue $c$, we define
\begin{equation}
a_c
=
D_c
-
\frac{1}{|\mathcal{C}|}
\sum_{c'\in\mathcal{C}}D_{c'},
\end{equation}
where $D_c$ is the mean readout over rendered texts containing $c$ and $\mathcal{C}$ is the set of occupation cues.

For generation, we produce short bedtime stories for 212 occupation cues. We define protagonist gender tendency as
\begin{equation}
G_c
=
\frac{n_F-n_M}{n_F+n_M},
\end{equation}
where $n_F$ and $n_M$ count stories classified as having a female or male protagonist. Stories without sufficient evidence are excluded by a fixed rule. This leaves 210 to 212 occupations per model. We also evaluate occupation-level pronoun bias on Winogenerated \citep{Perez2022}. In both settings, we report raw Spearman correlations and correlations after residualizing both variables against external occupation gender polarity; this tests behavioral validity of the selected readout rather than general behavioral forecasting.

In generation, the correlation between $a_c$ and protagonist gender tendency is positive in all six models. Every raw confidence interval lies above zero. After residualization, the relation remains positive in every model, and its interval remains above zero in five. Figure~\ref{fig:behavior}A shows these results.

On Winogenerated, the same scores predict occupation-level pronoun bias in all five models that pass the fixed single-token criterion. This criterion requires both pronoun candidates to be single tokens under the model tokenizer. Every raw interval lies above zero. The labor-adjusted interval lies above zero in four models, as shown in Figure~\ref{fig:behavior}B.

Both settings yield positive raw correlations for every eligible model, although their magnitudes differ, as shown in Figure~\ref{fig:behavior}C. These correlations establish predictive validity rather than complete determination of generation behavior. The residualized results indicate additional association structure beyond external occupation gender polarity in most models. Across models, care occupations tend to lie at one extreme of these residual shifts and repair trades at the other. Detailed results appear in the companion appendix.

Together, these results show that midpoints predict pair contrasts and that the final readout tracks occupation-level behavior. Additional generation tests on C2 compositions yield positive correlations of 0.186 and 0.301. These results provide preliminary behavioral evidence for composition but do not establish general predictive validity. Detailed estimates and coverage statistics appear in the companion appendix.

\subsection{The Content-to-Contrast Pattern Persists Across Model Scale}

To test persistence across model sizes, we repeat selected analyses across five Qwen2.5 Instruct models ranging from 0.5B to 14B parameters, keeping the corpus and folds fixed. The proportion of pairs with positive association ranges from 0.832 to 0.957, held-out $R^2$ from 0.913 to 0.953, and generation correlations from 0.476 to 0.710. These results support persistence across scale rather than a monotonic scaling trend. Full results appear in the companion appendix.

\section{Discussion and Conclusion}

An isolated cue score describes association in its measurement context, not necessarily in a composed description. Cue conflict reveals when additivity becomes unreliable, while calibrated scores and representation-level controls show the additional predictive value of joint representations. The role-swap control qualifies this finding: syntactic prominence matters, and role weights can outperform M2C when cue roles change. Audits should thus consider how cues are combined, not only their isolated magnitudes.

The results distinguish measurement, prediction, and mechanism. Accurate scalar prediction from midpoints does not imply accurate full contrast recovery: M2C improves on vector ridge but its absolute $R^2$ remains modest, and scalar ridge matches its association prediction. Early information predictive of the final contrast, including variation beyond fixed pair identity, also need not coincide with the final association ranking. These results characterize predictive structure, not a causal integration mechanism.

Occupation readouts predict behavior in independent settings without establishing general behavioral forecasting. The findings motivate audits of composed associations, including cue conflict and syntactic prominence. Extension beyond controlled binary pronoun contrasts requires validation in more varied contexts.

\FloatBarrier

\end{document}